\documentclass{article}
\usepackage{spconf,amsmath,graphicx}
\usepackage[hidelinks]{hyperref}

\def\x{{\mathbf x}}
\def\z{{\mathbf z}}
\def\L{{\cal L}}

\title{ZERO-SHOT CROSS-LINGUAL FACE-VOICE ASSOCIATION FROM FEW TRAINING IDENTITIES}
\name{Kapardi Mallampalli, Vardhini Padmanabhan, Raghu Sesha Iyengar}
\address{pi-labs, India}
\begin{document}
\ninept
\maketitle
\begin{abstract}
Face-voice association decides whether a face image and a voice recording
belong to the same person. We study this task with 70 English training
identities and a test language, Bangla, that is never heard in training.
Our system keeps 28 pretrained face and voice encoders frozen and learns
only linear two-tower maps on top of them. Encoders that retain attributes
shared by faces and voices outperform identity encoders, and the number of
distinct training identities is the main source of gain from external
data. On the Face-voice Association across LAnguages and
Gender (FLAG) 2027 benchmark, the system reaches a
mean equal error rate of 19.69\,\%, compared with 35.32\,\% for the official
baseline.
\end{abstract}
%
% Placed here so that it appears at the top of page 2.
\begin{figure*}[t]
\centering
\includegraphics[width=0.93\textwidth]{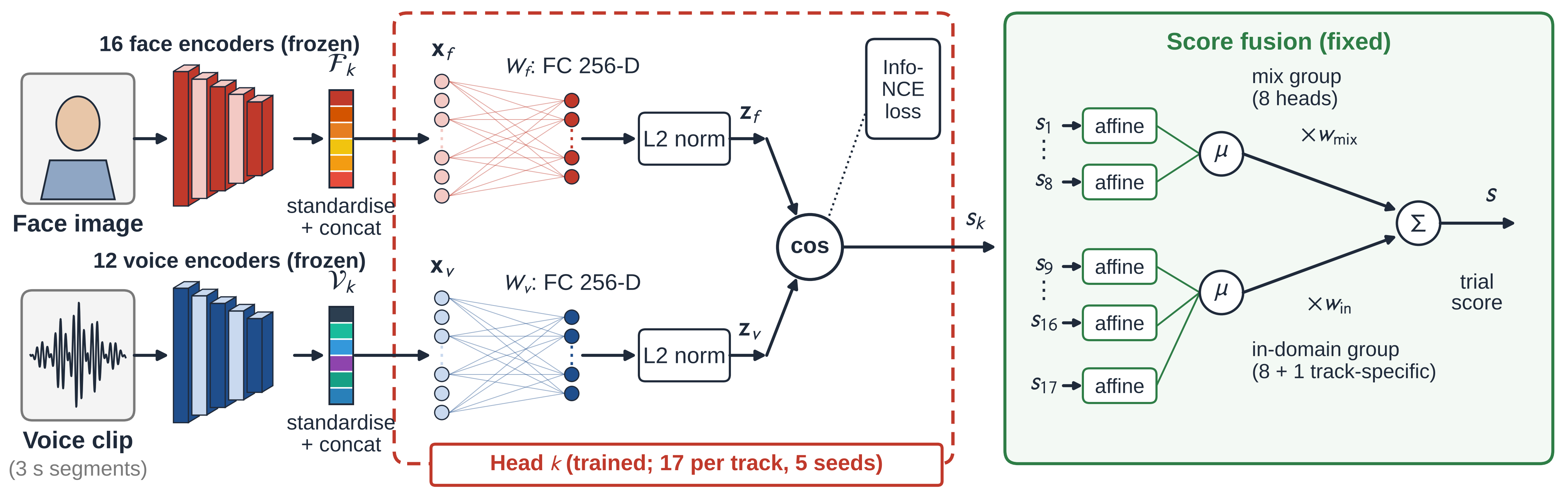}
\caption{Overall architecture. (Left) Two-stream pipeline: frozen encoders
feed head $k$ (dashed red box, the only trained part), which maps the
selected embeddings $\x_f$, $\x_v$ through linear layers $W_f$, $W_v$ and
scores their cosine $s_k$. (Right) Fixed score fusion of the 17 head scores
into the trial score $s$ (Eq.~\ref{eq:fusion}).}
\label{fig:arch}
\end{figure*}

\section{Introduction}
\label{sec:intro}

Face-voice association decides whether a face image and a voice recording
belong to the same person. The two modalities share only weak cues, such as
gender, age and physique \cite{nagrani2018svhf}. We address a harder
setting: only a few dozen labelled identities in one language are available
for training, and testing is on a language that is never heard.

Early work learned joint embeddings from pairs or triplets
\cite{nagrani2018svhf}. Nawaz et al. \cite{nawaz2019latent} learned a shared
latent space with a single-stream network and identity centroids, without
pair or triplet formation. The single-branch network (SBNet)
\cite{saeed2023sbnet} trains one shared branch on both modalities. Fusion
and orthogonal projection (FOP)
\cite{saeed2022fop} fuses the two embeddings under orthogonality
constraints, and PAEFF \cite{hannan2025paeff} aligns them in hyperbolic
space. MAV-Celeb \cite{nawaz2021mavceleb} and the FAME challenges
\cite{saeed2024synopsis,moscati2026fame} introduced the multilingual
setting. Leading systems used multi-stage training \cite{tao2024mfvksd},
age--gender features in a shared space \cite{simic2025shared}, or maximum
class separation \cite{moscati2026msm}. These methods build on recognition
embeddings, which tend to discard the attributes that faces and voices
share.

We make three contributions. First, we keep 28 encoders frozen and learn
only linear two-tower maps. Second, we train the heads on 11,154 external
identities without Bangla speech and oversample in-domain identities.
Third, we rank close systems on 300 held-out external identities, which
reproduced the test ranking.

\section{Methods}
\label{sec:method}

A trial is a pair $(f, v)$ of a face image and a voice clip, and a system
outputs a score $s(f,v)$. Each trial must be scored on its own. The test
set of the Face-voice Association across LAnguages and Gender (FLAG) 2027
Challenge \cite{flag2027plan} has two tracks. In the \emph{no\_gender}
track, impostors may be of either gender (392 English, 802 Bangla trials).
In the \emph{gender} track, they share the same gender (416 and 716
trials). The metric is the equal error rate (EER) averaged over the four
cells.

\subsection{Datasets}
\label{ssec:data}

The FLAG training set has 6,485 clips from 70 English-speaking identities
(13.2\,h), each a 16\,kHz voice clip with a $224\times224$ face image. To
supply more identities, the heads are also trained on 11,154 external
identities (489,645 clips) from VoxCeleb2 \cite{chung2018voxceleb2},
MAV-Celeb \cite{nawaz2021mavceleb}, LRS3 \cite{afouras2018lrs3} and the
VoxCeleb1 development set \cite{nagrani2017voxceleb}. VoxCeleb2 has no
per-clip language labels, so we remove all clips that Whisper
\cite{radford2023whisper} identifies as Bangla. Noisy clips and identities overlapping
with FLAG are removed with ArcFace \cite{deng2019arcface} similarity
thresholds.

\subsection{Proposed architecture}
\label{ssec:arch}

The architecture is shown in Fig.~\ref{fig:arch}. Only the linear heads are
trained. The 16 face encoders cover identity (ArcFace \cite{deng2019arcface},
AdaFace \cite{kim2022adaface}, VoxBlink2 \cite{lin2024voxblink2}),
vision--language (CLIP \cite{radford2021clip}, SigLIP
\cite{zhai2023siglip}, SigLIP\,2 \cite{tschannen2025siglip2}),
self-supervised features (ViT \cite{dosovitskiy2021vit}, DINOv2
\cite{oquab2024dinov2}, DINOv3 \cite{simeoni2026dinov3}, C-RADIOv4
\cite{ranzinger2026cradiov4}) and age. The 12 voice encoders cover speaker
identity (ECAPA-TDNN \cite{desplanques2020ecapa}, WeSpeaker
\cite{wang2024wespeaker}, WavLM-SV \cite{chen2022wavlm}), self-supervised
speech (WavLM, XLS-R \cite{babu2022xlsr}, Whisper), general audio (AST
\cite{gong2021ast}, CLAP \cite{wu2023clap}) and age and gender
\cite{burkhardt2023agegender}. Voice clips are cut into 3\,s segments whose
embeddings are averaged.

Head $k$ reads two to eight face encoders $\mathcal{F}_k$ and two to eight
voice encoders $\mathcal{V}_k$. Their embeddings are standardised with FLAG
statistics and concatenated into $\x_f$ and $\x_v$. Linear layers map them
to $\z_f = W_f \x_f / \|W_f \x_f\|$ and $\z_v = W_v \x_v / \|W_v \x_v\|$.
The heads are trained with a symmetric InfoNCE loss, as in CLIP
\cite{radford2021clip}:
\begin{equation}
\L = -\frac{1}{2B}\sum_{i,j} q_{ij}
\left[\log \sigma_j(\ell_{i\cdot}) + \log \sigma_j(\ell_{\cdot i})\right],
\label{eq:loss}
\end{equation}
where $\ell_{ij} = \tau^{-1} \z_{f,i}^{\top} \z_{v,j}$, $\sigma_j$ is the
softmax over the batch, and $q_{ij}$ is uniform over the samples that share
the identity of sample $i$. Each voice is paired with a face from another
clip of the same person.

The 70 FLAG identities make up only about 1\,\% of a uniformly sampled
batch. We therefore train two groups of eight heads. The \emph{mix} group
samples FLAG and English VoxCeleb2 identities uniformly. The
\emph{in-domain} group uses all corpora and draws 25\,\% of its batches
from FLAG and MAV-Celeb. One track-specific head is added to the in-domain
group. Each head score $s_k = \z_f^{\top} \z_v$ is mapped by a fixed affine
transform to $\tilde{s}_k$, and the fused score is
\begin{equation}
s = \textstyle\sum_{g} w_g \, |\mathcal{H}_g|^{-1}\sum_{k \in \mathcal{H}_g} \tilde{s}_k ,
\label{eq:fusion}
\end{equation}
where $\mathcal{H}_g$ is the set of heads in group $g$. The weights $w_g$
are chosen by nested cross-validation (CV).

Each head is trained with AdamW (learning rate $10^{-3}$, 100 warm-up
steps, weight decay $10^{-2}$) for 25 epochs of 150 steps, with batches of
64 voices from 32 identities and input dropout of 0.4. Stochastic weight
averaging \cite{izmailov2018swa} starts at epoch 10, and five seeds are
averaged. A group of heads trains in under an hour on one GPU from cached
embeddings.

\subsection{Experimental design}
\label{ssec:protocol}

The 70 FLAG identities are split into five identity-disjoint folds, and
fusion weights are selected by nested CV. As a second check, 300 external
identities (150 LRS3, 150 VoxCeleb1) were withheld from all heads.

\section{Results}
\label{sec:results}

\begin{table}[t]
\centering
\caption{EER (\%) on the FLAG 2027 test set. En: English (heard). Bn:
Bangla (unheard). FOP: official baseline (mean EER only).}
\label{tab:eval}
\setlength{\tabcolsep}{3pt}
\begin{tabular}{lccccc}
\hline
 & \multicolumn{2}{c}{no\_gender} & \multicolumn{2}{c}{gender} & \\
\cline{2-5}
System & En & Bn & En & Bn & Mean \\
\hline
FOP \cite{saeed2022fop}  & -- & -- & -- & -- & 35.32 \\
16 heads                 & \textbf{20.92} & 12.22 & 25.00 & 22.63 & 20.19 \\
+ track-specific         & \textbf{20.92} & \textbf{11.72} & \textbf{24.04} & \textbf{22.07} & \textbf{19.69} \\
\hline
\end{tabular}
\end{table}

\begin{table}[t]
\centering
\caption{Ablations by nested CV on the 70 FLAG identities, EER (\%).
no\_g., gender: the two tracks. $\Delta$: change in mean EER relative to
the reference, with a 95\,\% bootstrap interval; positive is worse.}
\label{tab:abl}
\fontsize{7.5}{8.8}\selectfont
\setlength{\tabcolsep}{2pt}
\begin{tabular}{lcccc}
\hline
Configuration & no\_g. & gender & mean & $\Delta$ [95\,\% CI] \\
\hline
Reference (mix + in-domain)    & 13.83 & 22.97 & 18.40 & -- \\
\hline
\multicolumn{5}{l}{\emph{(a) Encoder type, single head}} \\
identity encoders only         & 22.70 & 30.17 & 26.43 & +8.04 [5.3, 10.4] \\
+ vis.--lang., SSL, age        & 14.73 & 24.53 & 19.63 & +1.23 [$-$0.3, 2.5] \\
\hline
\multicolumn{5}{l}{\emph{(b) Training identities, 4 heads}} \\
FLAG only (70 ids)             & 20.46 & 31.38 & 25.92 & +7.52 [5.0, 10.3] \\
\;+ VoxCeleb2, 115 ids         & 19.87 & 31.23 & 25.55 & +7.16 [4.7, 10.0] \\
\;+ VoxCeleb2, 3,861 ids       & 14.50 & 24.04 & 19.27 & +0.87 [$-$0.2, 2.4] \\
\;+ 3$\times$ clips per id     & 14.35 & 23.68 & 19.02 & +0.62 [$-$0.1, 1.6] \\
\hline
\multicolumn{5}{l}{\emph{(c) Sampling, in-domain group}} \\
multilingual + MAV, uniform    & 14.09 & 23.92 & 19.01 & +0.61 [0.0, 1.4] \\
\;+ 25\,\% in-domain batches   & 13.96 & 23.02 & 18.49 & +0.10 [$-$0.5, 0.9] \\
\hline
\multicolumn{5}{l}{\emph{(d) Head groups}} \\
w/o in-domain group            & 14.47 & 24.05 & 19.26 & +0.87 [$-$0.1, 1.9] \\
w/o mix group                  & 14.46 & 23.35 & 18.90 & +0.51 [$-$0.3, 1.4] \\
\hline
\end{tabular}
\end{table}

\subsection{Model selection and test-set performance}
\label{ssec:r-eval}

Adding the track-specific heads changed the CV EER by only 0.33 points
(17.61 to 17.28\,\%), which is within the seed noise of 0.3--0.4 points. On
the held-out external identities, the gain was 0.37 points (interval
0.2--0.6). On the test set, it was 0.50 points, which confirms the held-out
ranking. The final system reaches a mean EER of 19.69\,\%
(Table~\ref{tab:eval}). This is 44\,\% lower than the official baseline.
The Bangla cells have lower EERs than the English cells, although no
Bangla speech was used in training. The gender track is harder in both
languages.

\subsection{Ablation study}
\label{ssec:r-abl}

Encoder type has the largest effect on a single head
(Table~\ref{tab:abl}a). A head built only on recognition encoders reaches
26.43\,\%. Adding vision--language, self-supervised and age encoders lowers
this to 19.63\,\%. The number of training identities is the main data
factor (Table~\ref{tab:abl}b). With FLAG alone, four heads reach
25.92\,\%. Adding 3,861 VoxCeleb2 identities lowers this to 19.27\,\%,
while tripling the clips per identity adds only 0.25 points. Multilingual
data help only with in-domain oversampling (Table~\ref{tab:abl}c), which
gives 0.52 points, mostly on the gender track. Both head groups contribute
(Table~\ref{tab:abl}d).

\section{Discussion}
\label{sec:discussion}

Recognition encoders are trained to be invariant to age and physique, the
cues that faces and voices share, whereas attribute-bearing encoders retain
them. More identities give the contrastive loss more varied impostors. The
two languages are tested on different identities, so the lower Bangla EERs
do not prove language independence.

\section{Conclusion}
\label{sec:conclusion}

Learning only linear maps over frozen encoders gives a mean EER of
19.69\,\% on FLAG 2027 without any Bangla training data. Code and
checkpoints are available at
\url{https://huggingface.co/kapardi93/FLAG2027-FaceVoice-mkapardi}.

% ---- Page 3: references only ----

\fontsize{8}{9}\selectfont
\bibliographystyle{IEEEbib}
\bibliography{paper_v005}

\end{document}